\documentclass[10pt,twocolumn,letterpaper]{article}

\usepackage{cvpr}              

\usepackage{xspace}
\newcommand{\model}{{BOLT}\xspace}

\usepackage{array}
\usepackage{tabularx}
\usepackage{multirow}
\usepackage[table]{xcolor}
\usepackage{amsmath}
\usepackage{amssymb}
\usepackage{booktabs}
\usepackage{lipsum}
\usepackage{graphicx}
\usepackage{float}
\usepackage{mwe}
\usepackage{bm}
\usepackage{dsfont}
\usepackage{makecell}
\usepackage{soul}
\newcommand{\ind}{\mathds{1}}
\usepackage[font=small]{caption}

\usepackage{tikz}
\usetikzlibrary{positioning,arrows.meta,calc}

\definecolor{cvprblue}{rgb}{0.21,0.49,0.74}
\usepackage[pagebackref,breaklinks,colorlinks,allcolors=cvprblue]{hyperref}

\def\confName{CVPR}
\def\confYear{2027}

\title{\texttt{\model}: Behavior Mode Learning Without Retraining Controllers for Heterogeneous Robots in Highly Unstructured Environments }

\author{Vignesh Rajagopal
\and
Rohan Chandra
}

\begin{document}
\twocolumn[{%
\renewcommand\twocolumn[1][]{#1}%
\maketitle
\begin{center}
    \centering
    \captionsetup{type=figure}
    \includegraphics[width=\textwidth]{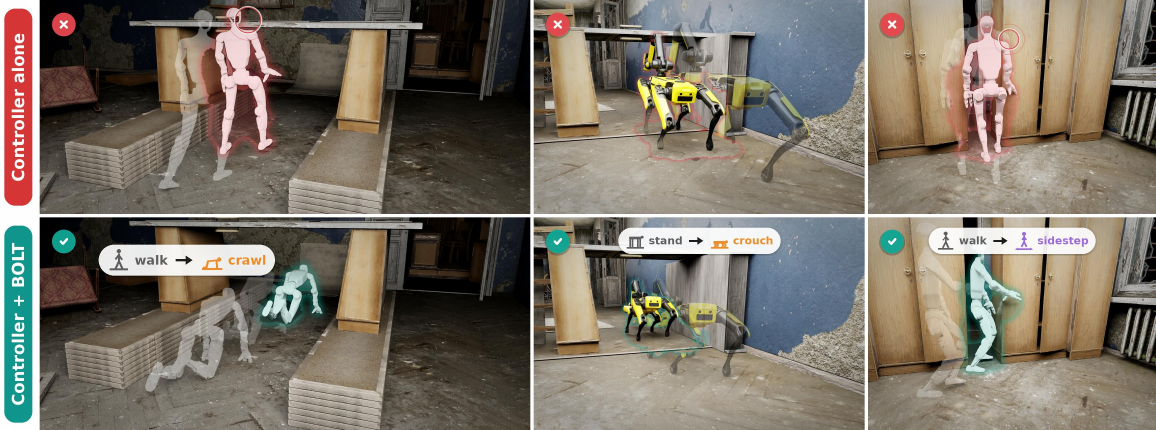}
    \captionof{figure}{\textbf{Summary:} \model enables a robot to execute diverse behaviors \textit{e.g.} crouching, crawling, and sidestepping, without having to retrain the controller each time for each specific behavior. \textit{(top)} A baseline controller that is by default trained to walk according to a default gait (walk straight) is unable to adapt in realtime, and fails to crouch at an overhang {(left, middle)} and sidestep through a narrow gap (right). \textit{(bottom)} \model on the other hand learns the select the appropriate behavior mode according to the environment in unseen environments in realtime across different robot embodiments.}
    \label{fig:cover}
\end{center}%
}]

\begin{abstract}

A typical approach to robot locomotion in highly unstructured environments is to retrain (or finetune) them for every scenario. Retraining, however, is not always possible or even successful. This is because even though retraining manages to bridge the sim2real gap which helps address robustness- and perception-related issues, it does not enable a robot to execute entire behavior modes that it did not see during retraining. For example, a walking humanoid robot would only be retrained across a vast distribution of the walking policy---it would not be retrained on crouching, crawling, and sidestepping. Therefore, a highly retrained walking humanoid policy would still fail to clear, say, an overhang. Our goal in this paper is to enable heterogeneous robots learn a diverse distribution of behavior modes without having to retrain the original controller.

The key technical idea in our approach is to encode tokens for the robot's environment (via RGB-D, and proprioception) as well as its physical capabilities (max speed, tilt limits etc.), which we call context tokens, and then match these tokens against the available behavior modes (as behavior mode tokens) using a transformer's cross-attention mechanism. The novelty of our algorithm is that the behavior mode tokens encode the future rollout effects of each behavior mode---that is, in addition to encoding, say, a crouch maneuver (which is basically a lowering of joints), it also takes into account the gait and trajectory of the robot as it moves in the crouched state. We compared our approach to state-of-the-art navigation and locomotion baselines in a challenging obstacle course and show that none of the baselines are able to succeed in that course unless they are deployed with our behavior distribution model, even when those baselines are finetuned. Furthermore, our approach is embodiment- and controller-agnostic: we show that our approach works with quadruped as well as humanoid robots.

\end{abstract}    
\section{Introduction}
\label{sec:Intro}

We focus on the task of deploying robots in highly unstructured environments, such as partially collapsed buildings, disaster zones, and cluttered indoor space, often in low light. Unlike structured or map-based navigation, these terrains present scene-specific challenges, such as low overhangs, narrow gaps, and slippery or rough floors, and require adaptive maneuvers. In such scenes, the robot has to be ready to perform a wide range of behaviors, not just a select few learned ones. 

What is needed is a single controller that is trained to execute a distribution of behaviors, and not just a single optimal action, along with a mechanism to choose the behavior the scene requires at that point in time. Many recent controllers already accept several behaviors, such as walking at different speeds, crouching, crawling, and sidestepping, but only their default one is used in most cases because producing an optimal behavior distribution is challenging due to several factors. First, the robot must be aware of its environment. To crouch, it needs to detect the free height available to it. Next, it should be aware of its own physical limits, that is, how much the robot can tilt and crouch. Lastly, it needs some predictive capability to be able to assess whether a trajectory and gait rollout induced by the corresponding behavior mode would be safe and successful.


Among the research and deployment of robots in unstructured environments, methods that build cost maps or check whether a path is feasible can only inform the robot when certain paths are blocked and how to reroute. On the other hand, a large body of work finetunes locomotion controllers using reinforcement learning using proprioception, RGB, depth, or a combination of all three in order to either learn terrain properties separately or directly learn the modified terrain-aware locomotion policy. Ultimately, these approaches are trained to produce a single optimal way of moving. For instance, a locomotion walking policy that is finetuned on challenging terrains will successfully learn to walk on these terrains, but it will still not know how to crouch or crawl or sidestep or execute any additional gait other than walking. 

Alternatively, one could retrain a walking locomotion policy to perform that specific behavior mode. However, retraining a single policy for every behavior mode for every scenario is impractical and intractable, as we demonstrate in Table.~\ref{tab:retrain_cost}.


Our method, \model{}, is a learned behavior distribution layer on top of the controller that can be used with different robot embodiments, where each robot understands its own capabilities. We learn a model that computes a distribution over behavior modes every $0.25$\,s, it looks at the scene (four RGB-D frames of the head camera), the recent motion of probability of success, falling, touching,an obstacle, and stalling. Each behavior mode is described by its effect measured in a short self-test of the controller, such as the body height and speed it produces, rather than by its name. An ensemble of five prediction head estimates how uncertain each prediction is, and the behavior mode with the highest success, penalized by uncertainty and fall risk, is sent to the controller as a setpoint, such as speed, body height, and pitch. The model is trained once in simulation, in seven environments, and is used in unseen scenes without retraining. 

\noindent\textbf{Our contributions:}
\begin{enumerate}
\item A hierarchical approach in which a high-level behavior distribution model is trained only once, in simulation, to produce a distribution over behavior modes for diverse scenarios, and is then used in mapless scenes without retraining or per scene tuning (Sec.~\ref{sec:approach}).
\item The behavior distribution model is shared across heterogeneous robots: each behavior mode is described by its measured effect from a short self-test and each robot by its embodiment, so the commands of different controllers and robots lie in one shared input space, and a single model serves heterogeneous embodiments in the same scene (Sec.~\ref{sec:commands}).
\end{enumerate}

\section{Related Work}
\label{sec:related}
In this section we review prior literature on traversability and cost-map navigation, gait and posture adaptation, generalist locomotion policies, and high level layers that select among the behaviors of a frozen low-level controller.

\subsection{Cost-Map Based Terrain Navigation}
These methods estimate how traversable each region of the terrain is and pass the result to a planner, which routes the robots around costly regions and sends a velocity command to the controller. They differ in their sensory input: Terrapin~\cite{sathyamoorthy2022terrapn} and WayFASTER~\cite{gasparino2024wayfaster} use vision-based prediction, EVORA~\cite{cai2024evora} performs risk-aware prediction, GrASPE~\cite{weerakoon2023graspe} and AMCO~\cite{elnoor2024amco} combines proprioception and exteroception. Across all of them, the output is a cost over the terrain and a velocity along the cheapest path: the way the robot moves stays fixed. In contrast, our method also uses exteroception and proprioception, but instead of assigning a cost to the mud or overhang and rerouting, it computes a distribution over the space of all potential locomotion and walking styles of the controller, so that the robot can, for example, crouch under the overhang instead of turning away from it. 

\subsection{Gait and Posture Adaptation}
A parallel line of work changes how the robot moves rather than where it goes, by adapting the gait parameters that a locomotion controller accepts as input, such as gait frequency, body height, and pitch. Switching gaits according to speed and terrain improves efficiency and robustness~\cite{fu2021minimizing, yang2021fast}, and Walk These Ways~\cite{margolis2022walkwaystuningrobot} trains a single policy that executes many gaits from a vector of gait parameters. CROSS-GAiT~\cite{seneviratne2024crossgait} regresses gait parameters such as step height and hip slay from vision and proprioception, and AMCO~\cite{elnoor2024amco} selects gaits and velocities from a fused vision and proprioception cost map. On humanoids, whole-body controllers accept commands over body height, pitch, waist rotation and gait frequency as inputs~\cite{xue2025hugwbc, cheng2024expressive, li2025amo}, and recent methods adapt these parameters from terrain cues with MPC and RL~\cite{kotecha2025realtimegaitadaptationquadrupeds} and TDGC~\cite{li2026tdgc}. However, these methods are designed for one robot type, and the adapter is trained per robot. We instead target heterogeneity: a single model, trained once, reads each robot's embodiment and the measured effect of each of its controller's behavior modes in a short self-test, so the same same model scores the gaits and postures of humanoid and quadruped controllers alike.


\subsection{Generalist and Trained Locomotion Policies}
Reinforcement learning has produced locomotion controllers that walk robustly over rough terrain~\cite{lee2020learning, rudin2022learning}, use perception to anticipate it~\cite{miki2022learning}, and even perform agile parkour~\cite{zhuang2023robot, cheng2024extreme, hoeller2024anymal}. Many of them adapt online by inferring the robot's dynamics from its proprioceptive history~\cite{kumar2021rma}, and the same recipe now drives full-size humanoids~\cite{radosavovic2024real}. Generalist policies go further and control many bodies with one network, across quadrupeds~\cite{feng2022genloco, shafiee2024manyquadrupeds}, legged and non-legged~\cite{bohlinger2024onepolicy, doshi2024scaling}, and unseen morphologies at test
time~\cite{liu2025locoformer}. In all of these, the adaptation lives inside the low-level controller, and each new
skill or environment requires retraining it with large-scale reinforcement learning. In contrast, we train a single
high-level model once and leave the given controller unchanged. Where generalist policies are robust to changes in the
robot's body, our method addresses changes in the environment, such as overhangs, narrow gaps, steps and clutter, rough and deformable terrain, and slippery or sticky surfaces, by predicting which of the controller's existing behavior modes will succeed there.

\subsection{High-level Selection Over A Frozen Controller}
The closest of work keeps a pretrained low-level controller fixed and adds a high-level layer that decides which of its behaviors, or which of its commands, to execute. Early work learned per-robot traversability in simulation to select the best robot from a team~\cite{Arena2020LearningTM}. Perceptive forward dynamics models predict the future states and risk of velocity commands for a single legged robot ~\cite{roth2025fdm}, and feasibility-guided planning pairs each specialized locomotion policy with a network that predicts its feasibility from an elevation map, so that a planner can choose which policy to run~\cite{luo2026feasibilityguidedplanningmultispecializedlocomotion}. VOCALoco~\cite{wu2025vocaloco} predicts the viability and energy cost of each pretrained skill and selects the cheapest viable one, recovery methods~\cite{he2024agile, lin2024onefilter} switch to a recovery policy or adjust velocity commands to avoid collisions, and predictive safety filters re-plan foot contacts~\cite{shirwatkar2026shieldlocoshieldinglocomotionpolicies}. A learned command adapter over velocity commands~\cite{li2026learnedcommandadapterworth} gained little over a fixed command scale, because velocity alone offers little headroom. Closest to ours, Sumo~\cite{zhang2026sumodynamicgeneralizablewholebody} keeps a whole-body policy fixed and searches for the torso pitch, roll and height targets  with sample-based MPC, which requires an accurate dynamics model of the robot and the scene and a hand-designed cost per task. Properties such as the friction of an oil-covered floor or the height of a collapsed
beam are not known in advance in a post-collapse environment. In contrast, our method learns directly from RGB-D and
proprioception the probability that each behavior mode of an unmodified controller will succeed, without a model of the scene, and applies across robots and controllers.

\section{Problem Formulation}
\label{sec:problem}
\begin{figure*}[t]
\centering
\definecolor{xfInk}{HTML}{111111}
\definecolor{xfOurs}{HTML}{1F5FBF}     
\definecolor{xfBeige}{HTML}{F3E4C9}    
\definecolor{xfOrange}{HTML}{D9622B}   
\definecolor{xfTeal}{HTML}{2BB39A}     
\definecolor{xfCrawl}{HTML}{F28C28}    
\definecolor{xfGrey}{HTML}{9A9893}     
\resizebox{\textwidth}{!}{%
\begin{tikzpicture}[
    font=\footnotesize,
    box/.style={draw, rounded corners=3pt, align=center, inner sep=3pt, line width=0.8pt, text=xfInk,
                minimum height=27mm, anchor=north},
    inbox/.style={box, fill=xfBeige, draw=xfOrange, align=left, text width=31mm},
    ctx/.style={box, fill=xfOurs!14, draw=xfOurs, text width=33mm},
    score/.style={box, fill=xfTeal!16, draw=xfTeal!85!black, text width=40mm},
    sel/.style={box, fill=xfCrawl!20, draw=xfCrawl!90!black, text width=38mm},
    exe/.style={box, fill=xfGrey!22, draw=xfGrey!80!black, text width=31mm},
    arr/.style={-{Stealth[length=5pt]}, line width=0.9pt, draw=xfInk},
    node distance=6mm]

  \node[inbox] (inp) {%
    \textbf{\small Inputs}\\[1pt]
    $\rightarrow$ Head-camera images $\mathcal{I}_t$\\
    $\rightarrow$ Proprioception ${h}_t$\\
    $\rightarrow$ Embodiment ${b}$ (URDF)\\
    $\rightarrow$ Self-test ${e}_c$, ${d}_c(u)$\\
    $\rightarrow$ Behavior modes $\mathcal{U}_c$};

  \node[ctx, right=of inp.north east, anchor=north west] (ctx) {%
    \textbf{\small Encode the context}\\[2pt]
    ${X}_t = [{V}_t; {C}_t; {H}_t; {B}_t; {E}_{c,t}]$\\
    (Eq.~\eqref{eq:context})\\[2pt]
    \textit{once per step, shared by all modes}};

  \node[score, right=of ctx.north east, anchor=north west] (score) {%
    \textbf{\small Score every behavior mode}\\[2pt]
    mode token ${\omega}_t(u)$ (Eq.~\eqref{eq:query})\\
    cross-attention to ${X}_t$ (Eq.~\eqref{eq:attn})\\
    $K$ ensemble members $\rightarrow \hat p^{\,j}_{k,t}(u)$, $\bar p^{\,j}_t(u)$, $\sigma^{j}_t(u)$\\
    (Eqs.~\eqref{eq:heads}, \eqref{eq:ens})\\[2pt]
    \textit{$F_\theta$ trained once, offline (Sec.~\ref{sec:training})}};

  \node[sel, right=of score.north east, anchor=north west] (sel) {%
    \textbf{\small Select a behavior mode}\\[2pt]
    $J_t(u) = \bar p^{\,\mathrm{succ}}_t - \kappa\,\sigma^{\mathrm{succ}}_t - \lambda\,\bar p^{\,\mathrm{fall}}_t$\\
$\hat u_t = \arg\max_{u \in \mathcal U_c} J_t(u)$\\
(Eqs.~\eqref{eq:utility} and~\eqref{eq:select})};

  \node[exe, right=of sel.north east, anchor=north west] (exe) {%
    \textbf{\small Controller}\\[2pt]
    ${a}_n = \pi_c({s}_n, \hat{u}_t)$\\ at its native rate\\
    heading from the local planner\\[2pt]
    \textit{setpoint held until the next step}};

  \draw[arr] (inp.east) -- (ctx.west);
  \draw[arr] (ctx.east) -- (score.west);
  \draw[arr] (score.east) -- node[above, font=\scriptsize, text=xfInk] {$\hat{y}_t(u)$} (sel.west);
  \draw[arr, draw=xfCrawl!90!black] (sel.east) -- node[above, font=\scriptsize, text=xfCrawl!90!black] {$\hat{u}_t$} (exe.west);

  \draw[arr, draw=xfOurs, dashed] (exe.south) -- ++(0,-4.5mm) -| (ctx.south);
  \node[font=\itshape\scriptsize, text=xfOurs, fill=white, inner sep=1pt]
      at ($(ctx.south |- exe.south)!0.5!(exe.south)+(0,-4.5mm)$)
      {$o_{t+1}$, every decision step ($\Delta t = 0.25$\,s)};
  \node[font=\itshape\footnotesize, above=0.5mm of score.north, text=xfInk] {At decision step $t$};
\end{tikzpicture}}
\caption{\textbf{Overview of \model{}.} At every decision step ($4$\,Hz), the head-camera images, the proprioceptive
history, the robot's embodiment, and the controller's self-test are encoded once into context tokens. Each behavior
mode of the controller becomes a mode token, reads the context through cross-attention, and an ensemble of outcome heads
predicts its probability of success, fall, contact, and stall. The behavior mode with the highest cautious score is sent
as a setpoint to the unmodified controller, while a local planner supplies the heading.}
\label{fig:overview}
\end{figure*}
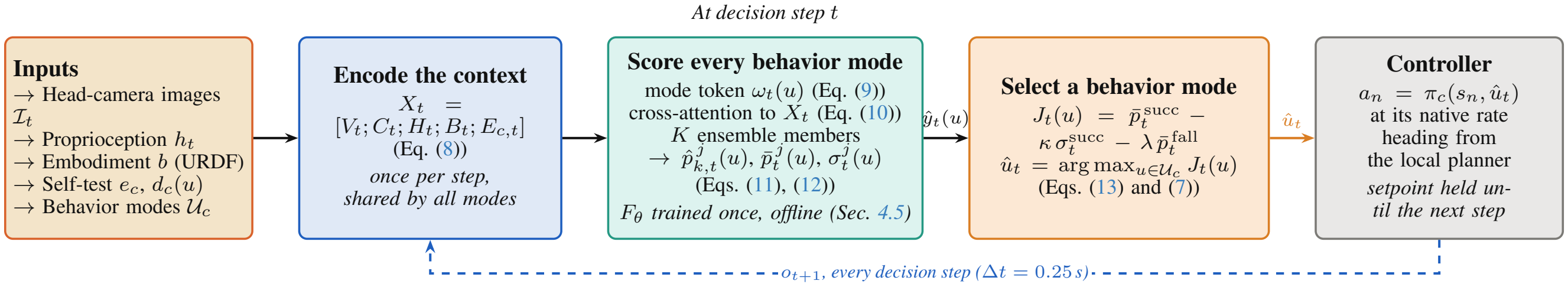

\paragraph{Locomotion with an off-the-shelf controller:} We consider the problem of robot locomotion in heterogeneous systems through a densely obstructed and perceptually degraded indoor spaces with an mapless environment. The robot starts at position $x_0$ and must reach a goal $g$ that is given only relative to the robot. An episode succeeds if the robot ends within $\epsilon = 0.5$\,m of the goal, $\lVert x_T - {g} \rVert \le \epsilon$, without falling and before the time limit $T_{\max}$.  At every decision step $t$, spaced $\Delta t=0.25$\,s apart, the robot observes,

{
\begin{equation}
  o_t = \bigl(\mathcal{I}_t,\; h_t,\; g_t\bigr),
  \label{eq:obs}
\end{equation}}

\noindent where $\mathcal{I}_t$ are the current and three earlier head camera RGB-D images, $0.5$\,s apart, $h_t = (h^{\mathrm{prop}}_t, h^{\mathrm{cmd}}_t)$ is the robot's history: $h^{\mathrm{prop}}_t$ holds $2$\,s of proprioception
at $50$\,Hz (joint positions, velocities, and torques, and base state), and $h^{\mathrm{cmd}}_t$ holds $6$\,s of executed behavior modes and base motion at $10$\,Hz. The goal $g_t$ is used only by a shared local planner that sets the heading for every method; the selector $q_t$ uses $\mathcal I_t$ and $h_t$
but not $g_t$ (Eq.~\eqref{eq:hier}).. An off-the-shelf locomotion controller $\pi_c$ maps the proprioceptive state $s_n$ at its control step $n$ and a command $u$ to joint targets, $a_n = \pi_c(s_n, u)$. This controller is used exactly as released and is never retrained. The command $u=(m, {v})$ consists of a mode $m \in \mathcal{M}_c$ and a vector of setpoints ${v} \in \mathcal{V}_c$ for that mode, such as forward speed, lateral speed, body height, and torso pitch, within the limits of the chosen controller. For example, a whole-body humanoid controller accepts walking at several speeds, crouch walking with a lowered pelvis, crawling and sidestepping, whereas a velocity-only controller accepts only the forward and lateral speed of a single walking mode. We define a finite command set  $\mathcal{U}_c = \{u^{1}, \dots, u^{N_c}\} \subset \mathcal{M}_c \times \mathcal{V}_c$, where $u^{1}$ is the controller's nominal walking command, the default walking mode. A local planner on the head camera, identical for all methods, supplies the heading.
\vspace{-10pt}
\paragraph{Single-command locomotion: } Such a controller is typically trained with reinforcement learning (RL) as 

{
\begin{equation}
  \pi_c = \operatorname*{arg\,max}_{\pi}\;
  \mathbb{E}_{u \sim \mathcal{D}(u)}\, \mathbb{E}_{\pi}\Bigl[\textstyle\sum_{n} \gamma^{n}\, r({s}_n, {a}_n, u)\Bigr],
  \label{eq:rl}
\end{equation}}

where $\mathcal{D}(u)$ is the training distribution of commands and the reward $r$ favors tracking the commanded mode and speed while staying up right. Given a command, $\pi_c$ returns a single action, but it does not decide which  command to execute. In standard deployment it is fixed to the nominal one, 

{
\begin{equation}
  {a}_n = \pi_c({s}_n, u_t), \qquad u_t = u^{1} \quad \forall t,
  \label{eq:single}
\end{equation}}

\noindent so the episode succeeds only if the nominal mode happens to suit the scene. \model{} instead lets a learned selector $q_t$ choose the behavior mode at each decision step, while the controller stays unchanged:


{\small
\begin{equation}
u_t \sim q_t\bigl(\cdot \mid \mathcal I_t, h_t, b, e_c, \{d_c(u)\}_{u\in\mathcal U_c}, \tau_t\bigr), \qquad a_n = \pi_c(s_n, u_t),
\label{eq:hier}
\end{equation}}

\noindent where the controller $\pi_c$ is unchanged and only the behavior-mode distribution $q_t$ is learned; single command locomotion (Eq.~\eqref{eq:single} is the special case $q_t(u) = \ind [{u=u^{1}}]$. Here ${b}$ is the robot's embodiment, taken from its URDF (body dimensions and joint layout), ${e}_c$ is the controller's capability, measured once in a short self-test on the flat ground, and ${d}_c(u)$ is the measure effect of command $u$ in that self-test (body height, width, forward \& lateral speed, and the transition from the command currently in force) and $\tau_t \in \mathbb R^2$ is the decision state, the time since the last behavior-mode switch and whether a
switch has occurred yet (Sec.~\ref{sec:commands}).. Whether a command succeeds depends jointly on the scene and on the controller. Let $y^{j}_t(u)$ denote the outcome of executing $u$ from the current step $t$ and the best command at every later decision step. It is a random variable revealed only when the episode ends at $T > t$:

{ 
\begin{equation}
\begin{aligned}
  y^{\mathrm{succ}}_t(u) &= \ind\bigl[\lVert {x}_T - {g} \rVert \le \epsilon,\ \text{no fall},\ T \le T_{\max}\bigr], \\
  y^{\mathrm{prog}}_t(u) &= \ell_T - \ell_t,
\end{aligned}
\label{eq:outcomes}
\end{equation}}
where $\ell_t$ is the path length traveled up to step $t$, and the binary outcomes $y^{\mathrm{fall}}_t$,
$y^{\mathrm{cont}}_t$, and $y^{\mathrm{stall}}_t$ indicate that after step $t$ the robot falls, a non-foot body part
touches an obstacle, or the episode ends without $0.1$\,m of progress for $T^{\mathrm{stall}}$. A good $q_t$ places its mass on behavior modes likely to succeed and unlikely to fall, using only $\mathcal I_t$, $h_t$, $b$, $e_c$, $d_c(u)$, and the decision state $\tau_t$. The outcome probabilities $\Pr\bigl\{\, y^{j}_t(u) = 1 \;\big|\; \mathcal I_t, h_t, b, e_c, d_c(u), \tau_t \,\bigr\}
$ are unknown in advance: they depend on the scene, perceived only through the camera, and on the controller's capability. Sec.~\ref{sec:approach} describes how \model{} learns them.

\section{Our Approach}
\label{sec:approach}
\model{} is a learned model that computes a distribution over behavior modes: from robot's camera, its recent motion, its embodiment, and the measured capability of its controller, it estimates how likely each behavior mode of the controller is to succeed in the scene ahead, and it hands the most promising one to the unmodified controller (Fig.~\ref{fig:overview}). It realizes the selector $q_t$ of Eq.~\eqref{eq:hier} in two steps. First a learned model predicts, for every behavior mode, the probabilities of the outcomes in Eq.~\eqref{eq:outcomes},

{
\begin{equation}
  \hat y_t(u) = F_\theta\big(\mathcal I_t, h_t, b, e_c, d_c(u), \tau_t, \eta_t(u)\big),
  \label{eq:model}
\end{equation}}

\noindent where $\theta$ are the learned weights and $\hat{y}_t(u) = \bigl(\hat{p}^{\,\mathrm{succ}}_t, \hat{p}^{\,\mathrm{fall}}_t,
\hat{p}^{\,\mathrm{cont}}_t, \hat{p}^{\,\mathrm{stall}}_t, \hat{y}^{\mathrm{prog}}_t\bigr)(u)$, with $\hat{p}^{\,j}_t(u)
\approx \Pr\bigl(y^{j}_t(u) = 1\bigr)$ for $j \in \{\mathrm{succ}, \mathrm{fall}, \mathrm{cont}, \mathrm{stall}\}$. Second, $q_t$ is a deterministic selector that places all its mass on one behavior mode:

{\small
\begin{equation}
\hat u_t = \arg\max_{u \in \mathcal U_c} J_t(u), \qquad q_t(u) = \ind[u = \hat u_t],
\label{eq:select}
\end{equation}}

\noindent where the score $J_t$ rewards predicted success and penalizes predicted falls and the model's uncertainty (Sec.~\ref{sec:heads}).. The layer runs at $4$\,Hz: at each decision step it scores every behavior mode in $\mathcal{U}_c$ and sends $\hat{u}_t$ to the controller as a setpoint, which the controller holds and executes at its native rate until the next decision step; the layer never produces joint targets. 
$F_\theta$ encodes the scene, the robot, and the controller once per step into context tokens
(Sec.~\ref{sec:context}), turns each behavior mode into a mode token (Sec.~\ref{sec:commands}), lets each mode token read the context by cross-attention (Sec.~\ref{sec:decoder}), and maps the result to outcome probabilities with an ensemble of heads (Sec.~\ref{sec:heads}). Scoring all $N_c = |\mathcal U_c|$ modes thus costs one encoder pass and $N_c$ light decoder passes, and $N_c$ may differ between controllers. All tokens have width $d_{\mathrm{model}} = 192$.

\subsection{Context Tokens}
\label{sec:context}

The context tokens summarize everything that does not depend on the mode being scored: what the camera sees, how the robot has been moving, its body, and its controller. They are computed once per step and queried by every mode token; the goal is used only by the local planner. The context $X_t \in \mathbb{R}^{L \times d_{\mathrm{model}}}$, $L = 183$ tokens, concatenates five token groups, each with its own encoder $\phi^{(\cdot)}$:

{
\begin{equation}
  {X}_t = \bigl[\,{V}_t;\; {C}_t;\; {H}_t;\; {B}_t;\; {E}_{c,t}\,\bigr].
  \label{eq:context}
\end{equation}}
\\
\textbf{Image tokens} ${V}_t = \phi^{\mathrm{V}}(\mathcal{I}_t)$ capture appearance, such as a shiny or muddy floor. The current RGB-D frame of the head camera is encoded by a frozen DINOv3 ViT-S/16 backbone, with a small convolutional stem for depth, into an $8 \times 8$ grid of $64$ tokens. The three previous frames give short-term memory of obstacles that have left the field of view, which matters while the robot is crouched and its camera points at the floor; each is average-pooled to $4 \times 4 = 16$ tokens. Every image token receives a learned frame-index embedding and an embedding of the frame's age; frames that are not yet available are masked.
\\
\textbf{Clearance-map tokens} ${C}_t = \phi^{\mathrm{C}}(I_{t-3:t})$ capture metric geometry. The depth frame is back-projected into a gravity-aligned, robot-centered top-down grid covering $6 \times 2.5$\,m ahead of the robot ($48 \times 20$ cells of $12.5$\,cm). Each cell has $14$ channels: the fraction of its points in ten bins of height above the floor, an observed flag, the point count, the lowest point above $0.1$\,m (the overhead clearance), and the highest point below $0.6$\,m (the top of a step or of clutter). A four-layer CNN with stride $4$ and a learned positional embedding turns the map into $12 \times 5 = 60$ tokens.
\\
\textbf{Proprioceptive tokens} ${H}_t = \phi^{\mathrm{H}}({h}_t)$ capture how the robot is currently moving from $h^{\mathrm{prop}}_t$. The last $2$\,s of joint positions, velocities, efforts and base motion are embedded per time step, pooled over joints, and processed by a two-layer transformer encoder over time. Four learned readout tokens summarize the motion, e.g., slipping or a lower body.
\\
\textbf{Body tokens} ${B}_t = \phi^{\mathrm{B}}({b}, {f}_t)$ describe the robot's size relative to the space ahead . Two tokens encode the robot's static embodiment ${b}$ (body dimensions and joint layout), and one token encodes $16$ scalar free-space measurements $f_t \in \mathbb{R}^{16}$ computed from the depth image, such as the minimum free height, the narrowest gap, and their distances.
\\
\textbf{Capability tokens} ${E}_{c,t} = \phi^{\mathrm{E}}({e}_c, {h}_t)$ describe what the controller can do, which is not visible from the names of its modes. A three-layer transformer encoder reads the controller's interface (one token per mode, with ranges but never names), a $32$-dimensional capability summary (e.g., body heights, speed range, lateral ability) and a table of the measured
response to each tested command, both from the self-test, patches of the self-test trajectory, and patches of the robot's own recent history (from $h^{\mathrm{cmd}}_t$). Learned group embeddings separate these sources, missing sources are masked rather than zero-filled, and four learned readout tokens form ${E}_{c,t}$.
    
\subsection{Mode Tokens}
\label{sec:commands}
Each behavior mode is represented by one \emph{mode token}, the query with which the model asks: how would this mode fare here? The token states what the mode physically does on this controller, whether switching to it now is risky, and whether the body it produces fits the space ahead:
\begin{equation}
  {\omega}_t(u) = \mathrm{MLP}_{\psi}\bigl([\,{d}_c(u);\; {\tau}_t;\; \eta_t(u)\,]\bigr) \in \mathbb{R}^{d_{\mathrm{model}}},
  \label{eq:query}
\end{equation}
The descriptor ${d}_c(u) \in \mathbb{R}^{35}$ is the measured effect of the mode from the self test: the body height and width it produces, its forward and lateral speed, and the measured transition from the mode currently in force, together with the normalized setpoints and flags marking, among others, the current and the nominal mode. The decision state ${\tau}_t \in \mathbb{R}^{2}$ describes the layer's own recent switching and is the same for every mode, the time since the layer last changed the mode (normalized by $5$\,s and capped at $1$), and a
flag for whether it has changed the mode at all in this episode. It lets the model learn that a switch shortly after another one is risky, because the body has not yet settled, and so avoids rapid switching back and forth. The fit margins ${\eta}_t(u) \in \mathbb{R}^{8}$ compare the mode's measured body height and width with the free height and gap at $f_t$ that mode's speed, would reach the constraint. Describing a mode by its measured effect, rather than by its name or raw setpoint, is what lets one model serve many controllers. Two humanoid controllers may both offer a crawl, but under different mode indices and with different height parameters; their raw setpoints look unrelated. Their measured effects, a low body moving slowly, are nearly the same, so the model receives nearly the same input for both and can transfer what it learned about crawling from one controller to the other.

\subsection{Cross-Attention Decoder}
\label{sec:decoder}
Different behavior modes depend on different parts of the scene: whether a crawl succeeds depends on the overhead clearance, whereas whether fast walking succeeds depends on the floor surface. The decoder therefore lets each mode token select the evidence relevant to it. It is a pre-norm transformer decoder with two layers. In each layer the mode token forms the query and the context tokens form the keys and values,

{
\begin{equation}
  \mathrm{Attn}\bigl(\omega_t(u), X_t\bigr) = \mathrm{softmax}\!\Bigl(\tfrac{(\omega_t(u) W^{Q})(X_t W^{K})^{\top}}{\sqrt{d_{\mathrm{head}}}}\Bigr) X_t W^{V},
  \label{eq:attn}
\end{equation}}


The attention weights the softmax weights state how much each context token matters for mode $u$, and the output is the weighted sum. Eq.~\eqref{eq:attn} is computed by four attention heads in parallel, each
with its own projections ${W}^{Q}, {W}^{K}, {W}^{V} \in \mathbb{R}^{d_{\mathrm{model}} \times
d_{\mathrm{head}}}$ into a space of size $d_{\mathrm{head}} = d_{\mathrm{model}}/4 = 48$, so that different heads can
attend to different evidence; their outputs are concatenated and followed by a feed-forward block. 
Mode tokens attend only to the context, never to each other, so the score of a mode does not depend on which other modes
are in $\mathcal{U}_c$. The output of the last layer, ${\xi}_t(u) \in \mathbb{R}^{d_{\mathrm{model}}}$, summarizes mode $u$ in the current scene.

\subsection{Outcome Heads, Ensemble, and Selection}
\label{sec:heads}
This stage turns $\xi_t(u)$ into outcome probabilities, estimates how far they can be trusted, and selects the mode. A single network can be confidently wrong in scenes unlike its training data, so we train an ensemble of $K = 5$ members, indexed by $k$: copies of the mode MLP, decoder, and heads with independent weights on the shared context encoders, which adds little cost. In member $k$, linear heads map $\xi_t(u)$ to outcome logits $z^{j}_{k,t}(u)$ and a progress value,
 
{
\begin{align}
  \hat{p}^{\,j}_{k,t}(u) &= \mathrm{sigmoid}\bigl(z^{\,j}_{k,t}(u)\bigr),
  \quad j \in \{\mathrm{succ}, \mathrm{fall}, \mathrm{cont}, \mathrm{stall}\}, \nonumber\\
  \hat{y}^{\mathrm{prog}}_{k,t}(u) &= f^{\mathrm{prog}}_{k}\bigl({\xi}_t(u)\bigr),
  \label{eq:heads}
\end{align}
}
where sigmoid is the logistic function. The members are combined by their mean and standard deviation,

{
\begin{align}
  \bar p^{\,j}_t(u) = \frac{1}{K}\sum_{k=1}^{K} \hat p^{\,j}_{k,t}(u), \nonumber\\
  \sigma^{j}_t(u) = \sqrt{\frac{1}{K-1}\sum_{k=1}^{K}\big(\hat p^{\,j}_{k,t}(u) - \bar p^{\,j}_t(u)\big)^2},
  \label{eq:ens}
\end{align}
}
and we set $\hat p^{\,j}_t(u) = \bar p^{\,j}_t(u)$ in the output $\hat y_t(u)$ of Eq.~\eqref{eq:model}, and the spread $\sigma^{j}_t(u)$ is largest for modes and scenes unlike the training data. Every behavior mode is scored with a pessimistic utility that rewards predicted success and penalizes both uncertainty and predicted falls,

{
\begin{equation}
 J_t(u) = \bar p^{\,\mathrm{succ}}_t(u) - \kappa\,\sigma^{\mathrm{succ}}_t(u) - \lambda\,\bar p^{\,\mathrm{fall}}_t(u),
\label{eq:utility}
\end{equation}
with $\kappa = \lambda = 0.5$, and the model's choice is
over the full set at every decision step. There is no threshold and no fallback to the nominal mode $u^{1}$; when to switch and how to leave a crouch or crawl are decided by the model through $\tau_t$ and the measured transition costs in $d_c(u)$.

\subsection{Training the Model $F_\theta$}
\label{sec:training}
The $F_\theta$ is the only learned component of \model{}. It is trained once, offline in simulation, on a limited set of environments, robots, controllers, and is then used without any fine-tuning in held-out scenes. Training it requires labels for the outcomes $y^{j}_t(u)$ of Eq.~\eqref{eq:outcomes}. These labels must compare behavior modes from the same situation, since a crawl that succeeds in one scene and walking that fails in another say nothing about which is better.  


\textbf{Loss.}The model is trained with a weighted sum of binary cross-entropy terms for the outcome heads, a robust regression term for progress, and a ranking term that, within one decision step, pushes the success logit of every successful branch above that of every failed branch:

{
\begin{align}
  \mathcal{L} ={}& \sum_{j} w^{j}\, \mathrm{BCE}\bigl(\hat{p}^{\,j}_{k,t}(u),\, y^{j}_t(u)\bigr) \nonumber\\
  &+ w^{\mathrm{prog}}\, \rho_{\delta}\bigl(\hat{y}^{\mathrm{prog}}_{k,t}(u),\, y^{\mathrm{prog}}_t(u)\bigr) \nonumber\\
  &+ w^{\mathrm{rank}} \!\!\sum_{(u^{+}, u^{-})}\!\! \log\Bigl(1 + e^{-\left(z^{\mathrm{succ}}_{k,t}(u^{+}) - z^{\mathrm{succ}}_{k,t}(u^{-})\right)}\Bigr),
  \label{eq:loss}
\end{align}
}

\noindent where $j \in \{\mathrm{succ}, \mathrm{fall}, \mathrm{cont}, \mathrm{stall}\}$. The set $\mathcal S$ contains, for each
ensemble member $k$, the decision steps $t$ in its bootstrap sample $\mathcal B_k$ ($80\%$ of steps) and the behavior modes
$u \in \mathcal U^{\mathrm{br}}_t$ executed from $t$ during branched collection, and $\mathcal P$ contains the pairs of
branches $(u^+, u^-)$ from the same decision step with $y^{\mathrm{succ}}_t(u^+) = 1$ and $y^{\mathrm{succ}}_t(u^-) = 0$.
$\rho_\delta$ is the smooth-L1 loss with $\delta = 0.1$, and we use $w^{\mathrm{succ}} = 1$, $w^{\mathrm{fall}} = 0.5$,
$w^{\mathrm{cont}} = w^{\mathrm{stall}} = 0.3$, $w^{\mathrm{prog}} = 0.2$, and $w^{\mathrm{rank}} = 0.5$.

\section{Experiments}
\label{sec:results}
Our experiments answer four key questions: Q1. Impact of the behavior distribution model---does adding \model{} on top of the controller improve navigation, compared with the same controller without \model{} and with state-of-the-art navigation and locomotion methods? Q2. Generalization---Does a model trained once on a limited set of scenes transfer to scenes it has never seen, and how does its training budget compare to fine-tuning an RL policy for every scenario? Q3. Heterogeneity---Can one model be used across different robot and controllers? Q4. Agility---Does \model{} keep the robot moving fast where the scene allows it, and also is it fast enough to run in real-time?
\begin{figure}[t]
\centering
\includegraphics[width=\columnwidth]{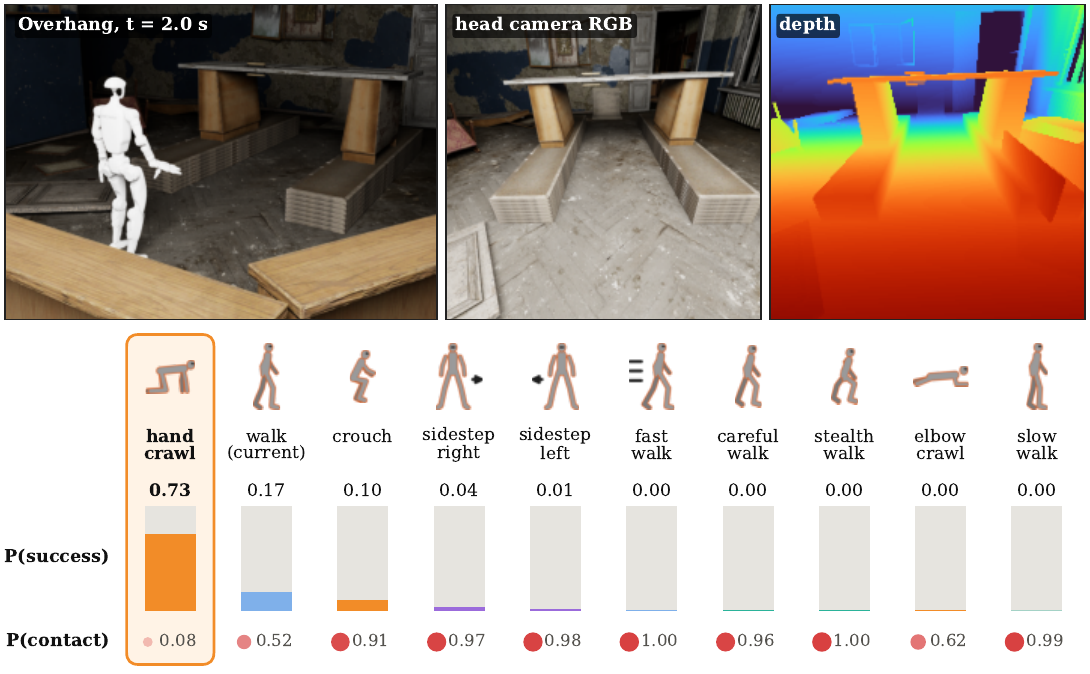}
\caption{\textbf{One decision of \model{} in the overhang scene} (G1, SONIC), 2.3\,m before the slab. \textit{(left)} the robot approaching the overhang. \textit{(middle, right)} the head-camera view of RGB and depth (brightened for print). \textit{(below)} \model{}'s predicted probability of reaching the goal and coming in contact with an obstacle for every behavior mode of the controller.Success probabilities are predicted independently for each behavior mode, so they need not sum to 1.}
\label{fig:predictionaccuracy}
\end{figure}

\begin{figure*}[t]
    \centering
    \includegraphics[width=\textwidth]{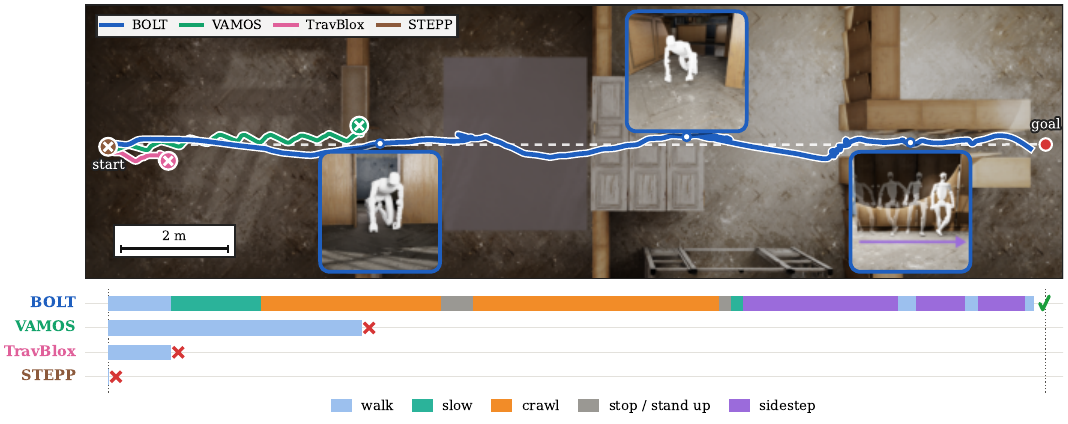}
    \caption{\textbf{Qualitative results.} Top down view of the held out, unseen strip of obstacle with each method's path from start to goal. Each receives the goal relative to the robot. Baselines and \model{} are shown by their median run out of 20 trials. The baselines fail to cross even the first obstacle.}
    \label{fig:obstaclecourse}
\end{figure*}



\subsection{Environments and Simulation Details}
\label{subsec: envs}

\noindent\textbf{Environments.} We evaluate on 2 scenario sets generated using NVIDIA Isaac Sim 5.1:  $(i)$ \textit{Slippery slopes:} Terrains with low friction such as wet, sticky, and mud. $(ii)$ \textit{Obstacles:} A set of scenarios, such as a low overhang, a fallen beam, and a narrow gap, that requires the robot to execute multiple different behaviors such as crouching, sidestepping, and crawling. We chose these scenarios sets as the problem statement originated from one of the scene, the partially collapsed school, where the nominal mode was not enough in several sections and we had to teleoperate the robot through them; We also found some surfaces were traversable with active adaptation. To push the limits we also evaluate \model{} on a range of distribution which includes friction levels, varying heights and widths of the obstacle to show how well \model{} generalizes across scenes (Table~\ref{tab:sweep_g1}).

\noindent \textbf{Simulation details and robots.} All scenarios are run in NVIDIA Isaac Sim 5.1 on the Unitree G1, Spot and Clearpath Jackal, under day \& night lighting. Training data comes from seven scenes with domain randomization for a total of $4{,}265$ decision steps for which up to five different behavior modes rolled out from the same simulator state. We branch several modes from the same simulator state to enable the model to learn which mode is better. Evaluation is done on a school scene which is held out of training, this held out scenario covers $8{,}817$ unseen decision steps($6{,}619$ on G1 and $2{,}198$ on Spot), more than twice the size of training set. We report metrics over 2 different sets of scenarios and every experiment is averaged over 20 trials.

\subsection{Baselines and Evaluation Metrics}
\label{subsec:baselines}
The following categories span a large portion of the literature today in navigation and locomotion in off-road terrains and we present a comparison with them in Table~\ref{tab:navigation}: cost map-based (TravBlox~\cite{patel2025hierarchicalgraphbasedterrainawareautonomous}, STEPP\cite{aegidius2025watchsteppsemantictraversability}), adaptive parkour (PHP \cite{wu2026perceptivehumanoidparkourchaining}) which does adaptive motions in high complex scenarios, feasibility-aware models (VAMOS~\cite{castro2025vamoshierarchicalvisionlanguageactionmodel}), and generalist policies (URMA~\cite{bohlinger2024onepolicy}). The method(s) selected from each category are representative of that category, as discussed in more detail in Section~\ref{sec:related}. We evaluate on \textit{Success rate (SR)}, the percentage of runs in which the robot reaches the goal without falling.

\subsection{Analysis and Discussion}

\begin{itemize}
    \item Table~\ref{tab:navigation} contains results from comparing \model{} with baselines (Section~\ref{subsec:baselines}). It answers Q1, Q3, \& Q4.
    \item Table~\ref{tab:sweep_g1} contains results of \model{} on how well the model generalizes to an obstacle course with different dimensions. It answers Q2.
    \item Table~\ref{tab:ablation} contains ablation results (Section~\ref{subsec:ablation}). It answers Q1, Q3, and Q4.
    \item Table~\ref{tab:retrain_cost} contains results of \model{} versus finetuning RL policies on every OOD scenario. It answers Q1 and Q2.
\end{itemize}



\begin{table}[t]
\centering
\caption{\textbf{Navigation and capability results}: Success rate (\%) averaged over 20 trials. \model{} runs with SONIC.  Best in \textbf{bold}. Obst.: obstacle course; Clut.: cluttered. $^{\star}$ SONIC. $^{\diamond}$ URMA on ANYmal C (no Spot policy). $^{\dagger}$ PHP never settled at the start. $^{\ddagger}$ over the 7 scenes PHP could start.}
\label{tab:navigation}
\small
\setlength{\tabcolsep}{3pt}
\renewcommand{\arraystretch}{1.35}
\resizebox{\columnwidth}{!}{%
\begin{tabular}{cclcccccc}
\toprule
 & & Scene & Travblox & PHP & VAMOS & STEPP & URMA & \textbf{\model{} (Ours)} \\
\midrule
\rowcolor{gray!20}
 & & Wet & 0 & n/a & 50 & 65 & \textbf{100}$^{\diamond}$ & \textbf{100} \\
 & \multirow{-2}{*}{\rotatebox[origin=c]{90}{\scriptsize\textit{Slippery}}} & Mud & 0 & n/a & 50 & 68 & \textbf{100}$^{\diamond}$ & 98 \\
\cmidrule{2-9}
\rowcolor{gray!20}
 & \rotatebox[origin=c]{90}{\scriptsize\textit{Obst.}} & Overhang & 0 & n/a & 0 & 5 & 0$^{\diamond}$ & \textbf{100} \\
\cmidrule{2-9}
 & \rotatebox[origin=c]{90}{\scriptsize\textit{Clut.}} & Door & 45 & n/a & \textbf{100} & 0 & 55$^{\diamond}$ & \textbf{100} \\
\cmidrule{2-9}
\rowcolor{gray!20}
 & \rotatebox[origin=c]{90}{\scriptsize\textit{Open}} & Sprint & 45 & n/a & \textbf{100} & 25 & \textbf{100}$^{\diamond}$ & \textbf{100} \\
\cmidrule{2-9}
\rowcolor{cyan!20}
 & \multicolumn{2}{l}{\textit{Avg. SR}} & 18 & n/a & 60 & 32 & 71 & \textbf{100} \\
\multirow{-7}{*}{\rotatebox[origin=c]{90}{\textbf{    Spot (RELIC)}}}
 & \multicolumn{8}{l}{\textit{Prediction} (120 runs): accuracy 99\%, false-safe 1\%} \\
\midrule
\rowcolor{gray!20}
 & & Oil & 5$^{\star}$ & 85 & \textbf{100}$^{\star}$ & 5$^{\star}$ & \textbf{100} & 65 \\
 & & Wet & 0$^{\star}$ & \textbf{100} & 65$^{\star}$ & 0$^{\star}$ & \textbf{100} & \textbf{100} \\
\rowcolor{gray!20}
 & \multirow{-3}{*}{\rotatebox[origin=c]{90}{\scriptsize\textit{Slippery}}} & Mud & 0$^{\star}$ & \textbf{98} & 85$^{\star}$ & 32$^{\star}$ & 55 & \textbf{98} \\
\cmidrule{2-9}
 & & Overhang & 0$^{\star}$ & 0 & 0$^{\star}$ & 0$^{\star}$ & 0 & \textbf{85} \\
\rowcolor{gray!20}
 & & Side walk & 0$^{\star}$ & 0$^{\dagger}$ & 0$^{\star}$ & 0$^{\star}$ & 0 & \textbf{30} \\
 & \multirow{-3}{*}{\rotatebox[origin=c]{90}{\scriptsize\textit{Obstacle}}} & Crawl & 0$^{\star}$ & 0 & 0$^{\star}$ & 0$^{\star}$ & 0 & \textbf{100} \\
\cmidrule{2-9}
\rowcolor{gray!20}
 & & Window & 0$^{\star}$ & 5 & 5$^{\star}$ & 0$^{\star}$ & 0 & \textbf{95} \\
 & \multirow{-2}{*}{\rotatebox[origin=c]{90}{\scriptsize\textit{Clut.}}} & Door & 41$^{\star}$ & 90 & 10$^{\star}$ & 0$^{\star}$ & 0 & \textbf{100} \\
\cmidrule{2-9}
\rowcolor{cyan!20}
 & \multicolumn{2}{l}{\textit{Avg. SR}} & 6 & 54$^{\ddagger}$ & 33 & 5 & 32 & \textbf{84} \\
\multirow{-10}{*}{\rotatebox[origin=c]{90}{\textbf{Unitree G1 (SONIC)}}}
 & \multicolumn{8}{l}{\textit{Prediction} (180 runs): accuracy 92\%, false-safe 8\%} \\
\bottomrule
\end{tabular}}
\end{table}

Table~\ref{tab:navigation} presents a comparison of \model on challenging out-of-distribution terrains and obstacle courses (See Section~\ref{subsec: envs}) pose a significant challenge for locomotion and navigation methods. It also shows Prediction over 120 runs: a run is predicted safe when the mean predicted success of the commands \model{} chose is $\ge 0.5$; accuracy = predicted outcome matches the real one, false-safe = predicted-safe runs that failed. The results from this work represent a big leap forward in the state of the art. Travblox, PHP, VAMOS, STEPP average roughly 50\% in challenging terrains and fail entirely in the obstacle course. This is because the obstacle course requires the robot to execute different behaviors. Table~\ref{tab:sweep_g1} presents the distribution of scenes, we did a sweep across 5 levels starting from easy to all the way the hardest. We used the same scenes in Table~\ref{tab:navigation} and created different levels of friction, height clearance, and gap width. And \model{} is clearly able to generalize and it fails only in the hardest severity as that is fundamentally very difficult. 

To test whether retraining the RL controller is a viable alternative, we retrained PHP~\cite{wu2026perceptivehumanoidparkourchaining} to add the one skill it lacks for our obstacle scenes, crouching (Table~\ref{tab:retrain_cost}). Following the PHP training pipeline, with the school overhang scene held out, we trained two teacher policies with privileged obstacle observations, one for walking and one for crouching (including getting back up and walking on), and distilled them into a single depth-camera student. The crouch teacher learned the skill, tracking the crouch reference to within 8\,mm, at a cost of $\approx$86 GPU-hours (43\,h on two GPUs); the full retrain including the student took 121 GPU-hours. [On the held-out overhang the retrained student succeeded in X/20 trials.] Scaling the same procedure to the released training budgets of SONIC~\cite{Luo_2026} and RELIC~\cite{zhu2025versatilelocomanipulationflexibleinterlimb} gives $\approx$68 and $\approx$38 GPU-hours per added skill. Such a retrain must be repeated for every missing skill, every scene category and every controller, whereas \model{} is trained once, in 0.2 GPU-hours, for both controllers and all categories, without modifying either controller.

\begin{table}[t]
\centering
\caption{\textbf{Difficulty sweep for the Unitree G1 (SONIC) with \model{}}. The first row of each scene gives its value (grey), the second the success rate (SR, \%) over 3 trials. $\mu_s$: static friction of the surface (underlined: the value used in Table~\ref{tab:navigation}). $h$: clearance under the obstacle (the standing G1 is 1.31\,m tall, its lowest crawl 0.64\,m). $w$: gap width.}
\label{tab:sweep_g1}
\small
\setlength{\tabcolsep}{4pt}
\renewcommand{\arraystretch}{1.2}
\newcommand{\swval}[1]{\textcolor{black!55}{\footnotesize #1}}
\begin{tabular}{cllccccc}
\toprule
 & \multirow{2}{*}{Scene} & & \multicolumn{5}{c}{Level (easy $\rightarrow$ hard)} \\
\cmidrule(lr){4-8}
 & & & 1 & 2 & 3 & 4 & 5 \\
\midrule
\rowcolor{gray!20}
 & & \swval{$\mu_s$} & \swval{0.30} & \swval{0.20} & \swval{0.12} & \swval{\underline{0.088}} & \swval{0.05} \\
\rowcolor{gray!20}
 & \multirow{-2}{*}[0.1ex]{Oil} & SR & 100 & 100 & 100 & 100 & 0 \\
 & & \swval{$\mu_s$} & \swval{0.40} & \swval{0.30} & \swval{\underline{0.20}} & \swval{0.15} & \swval{0.10} \\
 & \multirow{-2}{*}[0.1ex]{Wet} & SR & 100 & 100 & 67 & 100 & 0 \\
\rowcolor{gray!20}
 & & \swval{$\mu_s$} & \swval{0.45} & \swval{0.35} & \swval{\underline{0.25}} & \swval{0.18} & \swval{0.12} \\
\rowcolor{gray!20}
 \multirow{-6}{*}[0.6ex]{\rotatebox[origin=c]{90}{\textit{Slippery}}} & \multirow{-2}{*}[0.1ex]{Mud} & SR & 100 & 100 & 100 & 100 & 67 \\
\midrule
 & & \swval{$h$ (m)} & \swval{1.30} & \swval{1.20} & \swval{1.10} & \swval{1.00} & \swval{0.90} \\
 & \multirow{-2}{*}[0.1ex]{Overhang} & SR & 100 & 100 & 100 & 100 & 100 \\
\rowcolor{gray!20}
 & & \swval{$w$ (m)} & \swval{0.60} & \swval{0.50} & \swval{0.40} & \swval{0.35} & \swval{0.30} \\
\rowcolor{gray!20}
 & \multirow{-2}{*}[0.1ex]{Side walk} & SR & 100 & 100 & 100 & 33 & 33 \\
 & & \swval{$h$ (m)} & \swval{0.85} & \swval{0.80} & \swval{0.75} & \swval{0.70} & \swval{0.65} \\
 \multirow{-6}{*}[0.6ex]{\rotatebox[origin=c]{90}{\textit{Obstacle}}} & \multirow{-2}{*}[0.1ex]{Crawl} & SR & 100 & 100 & 100 & 100 & 100$^{\ast}$ \\
\bottomrule
\end{tabular}
\end{table}

\subsection{Ablation Study}
\label{subsec:ablation}
We include several ablations. $(i)$ First, 
we analyze the impact of \model{} on a controller by testing it without the layer, $(ii)$ Second, the decision layer is driven by heuristic fixed rules, hand picked mode for the given scene, $(iii)$ Velocity only: we only choose the velocity command and the posture is set to its default mode. The results (Table~\ref{tab:ablation}) show that the stock controller fails entirely to switch behaviors. 
\subsection{Real-World Results}
We also conducted real world experiments using the G1 humanoid robot in the overhang  and slab scenarios demonstrating sidestepping, crouching, and crawling behavior. Results are presented in the supplementary material.



\begin{table}[t]
\centering
\caption{\textbf{Cost of adapting by retraining the RL controller vs.\ \model{}.} \emph{Original}: compute reported for training each controller. \emph{Retrain}: adding a missing skill (e.g.\ crouching under an overhang) with a privileged teacher and a depth-camera student, measured for PHP, estimated ($\approx$) for RELIC and SONIC from their released training budgets at our measured simulation throughput. Data generation excluded for all rows n/r: not reported}
\label{tab:retrain_cost}
\small
\setlength{\tabcolsep}{4pt}
\renewcommand{\arraystretch}{1.35}
\begin{tabular}{llccc}
\toprule
\multirow{2}{*}{Controller} & \multirow{2}{*}{Robot} & Original & \multicolumn{2}{c}{Retrain (GPU-h)} \\
\cmidrule(lr){4-5}
 & & (GPU-h) & 1 cat. & 2 cat. \\
\midrule
SONIC~\cite{Luo_2026} & G1 & 21{,}000$^{a}$ & $\approx$68 & $\approx$136 \\
\rowcolor{gray!20}
PHP~\cite{wu2026perceptivehumanoidparkourchaining} & G1 & n/r$^{b}$ & 121 (meas.) & $\approx$242 \\
RELIC~\cite{zhu2025versatilelocomanipulationflexibleinterlimb} & Spot & n/r$^{c}$ & $\approx$38 & $\approx$76 \\
\midrule
\rowcolor{cyan!20}
\shortstack[l]{\textbf{\model{} (Ours)}\\(SONIC \& RELIC)} & both & -- & \multicolumn{2}{c}{\textbf{0.2}} \\
\bottomrule
\end{tabular}
\end{table}


\begin{table}[t]
\centering
\caption{\textbf{Ablation on Spot (RELIC) and Unitree G1 (SONIC)}: success rate (\%) averaged over 20 trials using same controller to show adaptability and behavior-mode switching (Section~\ref{subsec:ablation}) Obst.: obstacle course. 
Best in \textbf{bold}.}
\label{tab:ablation}
\small
\setlength{\tabcolsep}{3pt}
\renewcommand{\arraystretch}{1.35}
\resizebox{\columnwidth}{!}{%
\begin{tabular}{cclcccc}
\toprule
 & & Scene & Stock & Heuristic & Vel.\ only & \textbf{\model{} (Ours)} \\
\midrule
\rowcolor{gray!20}
\rotatebox[origin=c]{90}{\scriptsize\textbf{Spot}} & \rotatebox[origin=c]{90}{\scriptsize\textit{Obst.}} & Overhang & 0 & 25 & 0 & \textbf{100} \\
\midrule
 & & Overhang & 0 & \textbf{95} & 0 & 85 \\
\rowcolor{gray!20}
 & & Side walking & 0 & \textbf{35} & 0 & 30 \\
\multirow{-3}{*}{\rotatebox[origin=c]{90}{\textbf{G1}}} & \multirow{-3}{*}{\rotatebox[origin=c]{90}{\scriptsize\textit{Obst.}}} & Crawling & 0 & 5 & 0 & \textbf{100} \\
\midrule
\rowcolor{cyan!20}
\multicolumn{3}{l}{\textit{Avg. SR}} & 0 & 40 & 0 & \textbf{79} \\
\bottomrule
\end{tabular}}
\end{table}


\section{Conclusion, Limitations, and Future work}
We presented \model{}, a learned behavior distribution that sits on top of an existing locomotion controller and picks, from the setpoints the controller already accepts, the one most likely to get the robot through the scene. Without retraining the locomotion policy, it lets Spot and the G1 crouch under overhangs, crawl under low slabs and sidestep through narrow passages that neither the stock controllers nor the navigation baselines could pass.

At the same time, our results show some limitations. \model{} is the learned layer on top of the controller: so the limitation with the modes depends on the controller, one that only accepts velocity commands\cite{bohlinger2024onepolicy}, leaves \model{} nothing to choose other than the speeds, as the robot is only as capable as its inputs allow. Our model is also trained only on indoor obstacle scenes, and on terrain where the default behavior already works, but \model{} sometimes selects low modes such as crawling where walking would succeed, which we trace to a shift between the command history seen in training and at test time. This leaves several questions for future work: Can a short calibration self-test on a new controller make \model{} transfer to a controller it has never seen? Once transferred to the new controller, can the model perform new behavior modes that it has not seen before?

\section{Acknowledgement}
This research was supported by the NVIDIA Academic Grant Program using four RTX PRO 6000 Blackwell GPUs, which enabled us to perform experiments in NVIDIA Isaac Sim 5.1 at full scale. We also thank the University of Virginia for providing the computational resources, research facilities, and experimental space for this work.

\subsection*{LLM Usage Statement}
\textit{\ul{No LLM or AI} was used to \ul{write} OR \ul{edit text}, OR to prepare \ul{ideas}, \ul{hypotheses} and \ul{conclusions}.} Additionally, the research problem, the method design decisions, the interpretation of results and the choice of experiments were all made by the authors. We used Anthropic Claude extensively for coding and running experiments. It wrote substantial parts of the software, data pipeline, the model, the training code, the cloning and running the baseline's code base, and creating figures under the authors guidance. It also was used used and it launched and monitored simulation runs, data quality checks via workers.

\bibliography{references}
\bibliographystyle{IEEEtran}
\clearpage
\setcounter{page}{1}
\maketitlesupplementary

\section{Training Data}
\label{sec:suppl_data}
We train on decision steps where several modes were run from the same simulator state (Sec.~4.5). Here we describe how the data is collected and how the labels $y_t^j(u)$ of Eq.~5 are computed. Two models have been used; model~A trained on 4,265 decision steps was the one used in the paper.  And, model~B, trained on 4,730 decision steps ws the one used in Fig.~\ref{fig:arch_realtime} and the analysis of crawling. This is a the latest version of the model ~A, it adds daylight and stand-up data and a time rule on success, and removes the command channels from the 2\,s proprioceptive input. The two are otherwise trained the same way.
\vspace{-10pt}
\paragraph{Branched collection.} We pause a run at selected decision steps $t$ and save the simulator state. From this
state we run several modes $u \in \mathcal{U}^{\mathrm{br}}_t$, one at a time. Each run is a \emph{branch}: it holds one
mode until the trial ends. The branches of a step start from the same state and differ only in the mode. On average we
run about 5 modes per step.

One mode is often not enough: the robot may need to walk up to an overhang, crawl under it, and stand up again. We
therefore also pause some branches and branch again. For example, we pause a walk before an overhang and try crouching
and crawling, then pause the crawl and try to keep crawling or stand up. For each branch we record whether the robot
reached the goal (success), fell, touched an obstacle with a part other than its feet (contact), or stopped making
progress (stall), and the distance it advanced along the path (progress). For successful branches we also record the
time to the goal.
\vspace{-10pt}
\paragraph{Backup relabel.} A branch holds one mode to the end, but at run time the robot can switch. Walking 2\,m before
an overhang fails if the robot keeps walking, but succeeds if it crouches 1\,m later. If a branch was branched again at a
later step $t'$, we replace its label with that of the best mode at $t'$: first by success, then no fall, then shortest
time. We go backward from the last step of each run. For model~B, 2,842 of the 16,894 training branches collected along
runs were relabeled; 651 changed from failure to success and none from success to failure. Some modes reach the goal but are slow, such as crawling through an open
room. For branches collected along runs, a success counts only if it takes at most 1.5 times as long as the fastest
successful mode of the same step. The other labels do not change.
\vspace{-10pt}
\paragraph{Evaluation scenarios.} Fig.~\ref{fig:supp_scenarios} shows the evaluation scenes without the robot. The outdoor
scenes vary the ground surface and friction. The indoor scenes place the school's furniture, doors and debris on the
robot's path. No school or gym data is used to train model~A or~B (Sec.~\ref{sec:suppl_impl}).

\begin{figure*}[!t]
\centering
\includegraphics[width=0.9\linewidth]{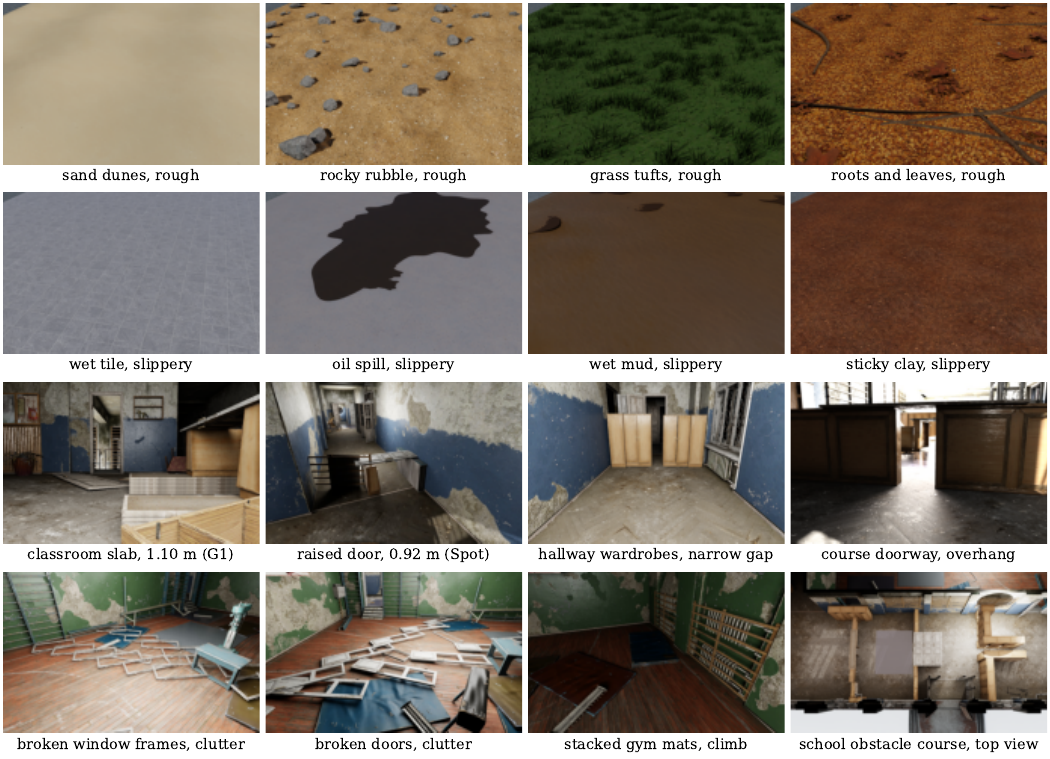}
\caption{\textbf{Evaluation scenarios.} Rows 1--2: rough and slippery terrains. Row 3: obstacle scenes that require
crouching, crawling or sidestepping. Row 4: cluttered school scenes, the stacked gym mats, and a top view of the school
obstacle course.}
\label{fig:supp_scenarios}
\end{figure*}

\section{Implementation}
\label{sec:suppl_impl}
\paragraph{Architecture and training.} Tab.~\ref{tab:supp_hparams} lists the hyperparameters. Models~A and~B are trained without school data. And, training takes 13\,min (A) or 15\,min (B) on on GPU.

\begin{table}[!ht]
\centering
\caption{\textbf{Hyperparameters} of models~A and ~B}
\label{tab:supp_hparams}
\small
\setlength{\tabcolsep}{4pt}
\begin{tabular}{@{}p{0.42\columnwidth} p{0.54\columnwidth}@{}}
\toprule
Parameter & Value \\
\midrule
Token width $d_{\mathrm{model}}$, heads, $d_{\mathrm{head}}$ & 192, 4, 48 \\
Context tokens $L$ & 183 \\
Decoder & 2 layers, pre-norm, FFN 768, dropout 0.1 \\
Mode MLP $\mathrm{MLP}_\psi$ & $45 \rightarrow 192 \rightarrow 192$, GELU \\
Image backbone & DINOv3 ViT-S/16, frozen, $224\times 224$ \\
Ensemble $K$, bootstrap & 5 members, 80\% of decision steps \\
Selection $\kappa$, $\lambda$ & 0.5, 0.5 \\
Optimizer & AdamW, weight decay 0.05 \\
Learning rate & $3\!\times\!10^{-4}$ (modes, decoder, heads), $1\!\times\!10^{-4}$ (context encoders) \\
Schedule & one-cycle, 10\% warm-up \\
Batch, epochs, steps & 16 decision steps, 25, 7,375 \\
Gradient clipping, precision & 1.0, bfloat16 \\
Augmentation & fingerprint noise 5\%; drop self-test 15\%, its trajectory 30\%, history 25\% \\
Decision rate & 4\,Hz ($\Delta t = 0.25$\,s) \\
\bottomrule
\end{tabular}
\end{table}
\vspace{-10pt}
\paragraph{Controllers.} We use SONIC, AMO, GR00T WBC, URMA and Isaac Lab (rough) on the G1, and RELIC on Spot, all with
their released weights. For training we also add variants of every controller except SONIC, which change its command
interface but not its policy; they make up 42\% of the decision steps. If a controller has no discrete modes, we build
candidates from four body heights, three torso pitches, five forward speeds, and lateral walking where available. If it
has discrete modes, each moving mode is used at three speeds and each static mode once. We pick the behavior modes from
these candidates by their measured effect.
\vspace{-10pt}
\paragraph{Modes at run time.} While the robot is upright, \model{} scores 10 modes for SONIC and 5 for Spot. In the collected data, standing up from a low SONIC mode includes 3\,s stop.

\section{System Architecture}
\label{sec:supp_arch}
Fig.~\ref{fig:arch_realtime} shows \model{} at run time. The controller runs at 50\,Hz, reads the joint states and IMU, and
sends joint targets. \model{} runs at 4\,Hz, scores every available mode from the head camera and the robot's history,
and sends the best one to the controller, which holds it until the next decision. The local planner sets the heading and
is the same for every method. The self-test ($e_c$, $d_c(u)$) is measured once per controller, before training. All
experiments run in NVIDIA Isaac Sim 5.1 with 200\,Hz physics. In the example of Fig.~\ref{fig:arch_realtime}, a door slab rests on boxes on two filing
cabinets, with its underside at 1.30\,m, just below the top of the standing G1. From the
camera, depth and joint inputs, \model{} predicts a success of 0.81 for crouching and 0.66
for walking, and it chooses to crouch.

\begin{figure*}[t]
\centering
\includegraphics[width=0.9\linewidth]{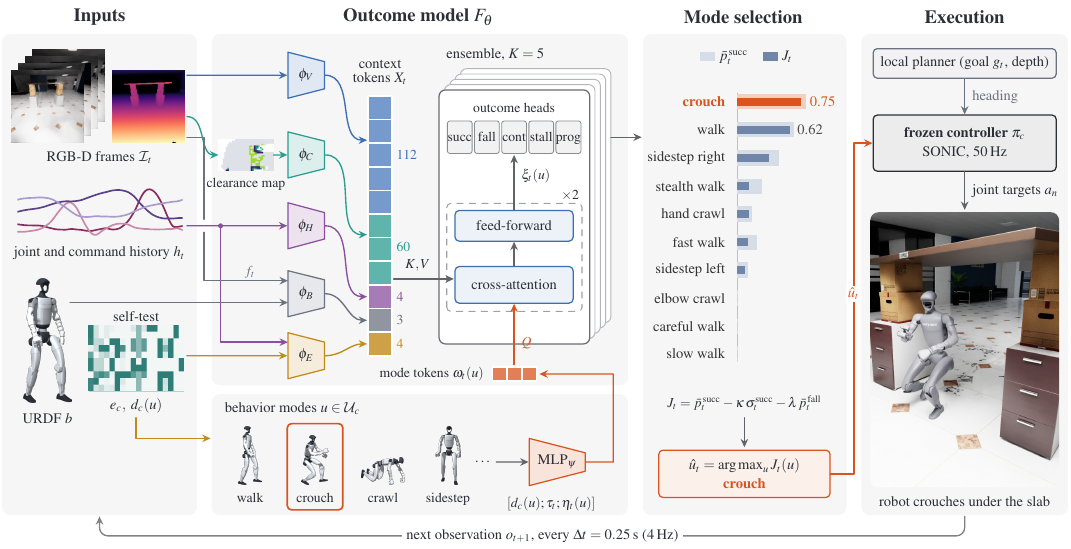}
\caption{\textbf{\model{} at run time} (G1, SONIC; overhang with 1.30\,m clearance). RGB-D frames, joint and command
history, embodiment and self-test are encoded into 183 context tokens. Each behavior mode becomes a mode token that
attends to them, and five ensemble members predict its outcomes. Here crouching scores highest, and the frozen controller
executes it until the next decision. Inputs and scores are from one recorded decision; the right image is from the same
run, 3.8\,s later. Not all 10 modes are drawn.}
\label{fig:arch_realtime}
\end{figure*}
\vspace{-50pt}
\section{Difficulty Sweep with 20 Trials}
\label{sec:supp_sweep}
\vspace{-20pt}
Table~2 of the main paper uses 3 trials per level. Tab.~\ref{tab:supp_sweep20} repeats it with 20 trials and the same model
and scenes. The slippery scenes are in daylight. Indoor scenes too dark for the camera are run at night with the
head light: all runs at 1.30\,m, about a quarter of the side-walk runs, and at most 3 of 20 at the other heights. The success rate is at least 85\% at the first three levels of every scene and drops at the hardest ones. Some levels
are lower than with 3 trials: oil at $\mu_s = 0.088$ is 65\% (was 100\%), wet tile at $\mu_s = 0.15$ is 60\% (was
100\%), and mud at $\mu_s = 0.18$ is 75\% (was 100\%). The side walk at 0.35 and 

\begin{table}[H]
\centering
\caption{\textbf{Retraining PHP to crouch vs.\ \model{}} (Stock SONIC), held-out school overhang (1.10\,m).
FOV: vertical camera view. Iter.: training iterations ($+$: warm start from the previous student). GPU-h: training only.
Onset: reference crouches started in training (pelvis drop $>$10\,cm within 1\,s). SR: success rate. F / S: falls / stalls.. $^{a}$Privileged obstacle state. $^{b}$All scenes, both controllers, incl.\ the model initializing its encoders.}
\label{tab:supp_php}
\small
\setlength{\tabcolsep}{3pt}
\renewcommand{\arraystretch}{1.15}
\resizebox{\columnwidth}{!}{%
\begin{tabular}{lcccccc}
\toprule
Version & FOV & Iter. & GPU-h & Onset & SR & F / S \\
\midrule
Released PHP & 58.6$^{\circ}$ & -- & -- & -- & 0/20 & 0 / 20 \\
\rowcolor{gray!20}
Teachers$^{a}$ & priv. & 70k & 86 & -- & -- & -- \\
Student v1 & 58.6$^{\circ}$ & 10k & 35 & 8\% & 0/94 & 78 / 16 \\
\rowcolor{gray!20}
Student, wide FOV & 82.3$^{\circ}$ & $+$4k & $\approx$14 & 33\% & 0/45 & 37 / 8 \\
\quad + clutter & 82.3$^{\circ}$ & $+$5k & $\approx$19 & 28\% & 0/52 & 45 / 7 \\
\rowcolor{gray!20}
\quad + longer training & 82.3$^{\circ}$ & $+$5k & $\approx$18 & 19\% & 0/52 & 46 / 6 \\
\midrule
\rowcolor{cyan!20}
\textbf{\model{} (Ours)} & 82.3$^{\circ}$ & -- & \textbf{1}$^{b}$ & -- & \textbf{20/20} & 0 / 0 \\
\bottomrule
\end{tabular}}
\end{table}

0.30\,m is 55\% and 20\% (both were 33\%).
Most failures on slippery surfaces are falls, and all side-walk failures are stalls. The overhang and crawl scenes succeed
at every level; at 0.65\,m only 8 of the 20 scenes could be built. Figs.~\ref{fig:supp_film_fric}
and~\ref{fig:supp_film_geom} show example runs.
\begin{table}[H]
\centering
\caption{\textbf{Difficulty sweep with 20 trials} for the Unitree G1 (SONIC) with \model{}, same scenes and levels as
Table~2 of the main paper. For each scene, the rows give the value of the swept dimension, the success rate (SR, \%)
over 20 trials, and the number of failed trials that were falls / stalls (F / S). $\mu_s$: static friction (underlined:
the value used in Table~1); $h$: clearance under the obstacle; $w$: gap width. $^{\ast}$8 trials: only 8 of the 20
seeded scenes could be built from the scene's own assets at this clearance.}
\label{tab:supp_sweep20}
\small
\setlength{\tabcolsep}{4pt}
\renewcommand{\arraystretch}{1.0}
\newcommand{\swv}[1]{\textcolor{black!55}{\footnotesize #1}}
\resizebox{\columnwidth}{!}{%
\begin{tabular}{cllccccc}
\toprule
 & Scene & & \multicolumn{5}{c}{Level (easy $\rightarrow$ hard)} \\
\cmidrule(lr){4-8}
 & & & 1 & 2 & 3 & 4 & 5 \\
\midrule
\rowcolor{gray!20}
 & & \swv{$\mu_s$} & \swv{0.30} & \swv{0.20} & \swv{0.12} & \swv{\underline{0.088}} & \swv{0.05} \\
\rowcolor{gray!20}
 & & SR & 100 & 100 & 90 & 65 & 5 \\
\rowcolor{gray!20}
 & \multirow{-3}{*}{Oil} & \swv{F / S} & \swv{0 / 0} & \swv{0 / 0} & \swv{2 / 0} & \swv{7 / 0} & \swv{18 / 1} \\
 & & \swv{$\mu_s$} & \swv{0.40} & \swv{0.30} & \swv{\underline{0.20}} & \swv{0.15} & \swv{0.10} \\
 & & SR & 85 & 95 & 85 & 60 & 15 \\
 & \multirow{-3}{*}{Wet tile} & \swv{F / S} & \swv{2 / 1} & \swv{1 / 0} & \swv{3 / 0} & \swv{8 / 0} & \swv{16 / 1} \\
\rowcolor{gray!20}
 & & \swv{$\mu_s$} & \swv{0.45} & \swv{0.35} & \swv{\underline{0.25}} & \swv{0.18} & \swv{0.12} \\
\rowcolor{gray!20}
 & & SR & 95 & 100 & 100 & 75 & 60 \\
\rowcolor{gray!20}
 \multirow{-9}{*}{\rotatebox[origin=c]{90}{\textit{Slippery}}} & \multirow{-3}{*}{Mud} & \swv{F / S} & \swv{0 / 1} & \swv{0 / 0} & \swv{0 / 0} & \swv{5 / 0} & \swv{7 / 1} \\
\midrule
 & & \swv{$h$ (m)} & \swv{1.30} & \swv{1.20} & \swv{1.10} & \swv{1.00} & \swv{0.90} \\
 & & SR & 100 & 100 & 100 & 100 & 100 \\
 & \multirow{-3}{*}{Overhang} & \swv{F / S} & \swv{0 / 0} & \swv{0 / 0} & \swv{0 / 0} & \swv{0 / 0} & \swv{0 / 0} \\
\rowcolor{gray!20}
 & & \swv{$w$ (m)} & \swv{0.60} & \swv{0.50} & \swv{0.40} & \swv{0.35} & \swv{0.30} \\
\rowcolor{gray!20}
 & & SR & 100 & 100 & 85 & 55 & 20 \\
\rowcolor{gray!20}
 & \multirow{-3}{*}{Side walk} & \swv{F / S} & \swv{0 / 0} & \swv{0 / 0} & \swv{0 / 3} & \swv{0 / 9} & \swv{0 / 16} \\
 & & \swv{$h$ (m)} & \swv{0.85} & \swv{0.80} & \swv{0.75} & \swv{0.70} & \swv{0.65} \\
 & & SR & 100 & 100 & 100 & 100 & 100$^{\ast}$ \\
 \multirow{-9}{*}{\rotatebox[origin=c]{90}{\textit{Obstacle}}} & \multirow{-3}{*}{Crawl} & \swv{F / S} & \swv{0 / 0} & \swv{0 / 0} & \swv{0 / 0} & \swv{0 / 0} & \swv{0 / 0} \\
\bottomrule
\end{tabular}}
\end{table}


\section{Adding a Skill by Retraining PHP}
\label{sec:supp_php}
We retrained PHP~\cite{wu2026perceptivehumanoidparkourchaining} to add crouching, the skill it lacks for our obstacle
scenes. We followed its training pipeline: two teachers with privileged obstacle observations, one for walking and one
for crouching, distilled into one student that sees only the depth camera. The test scene is the school overhang with
1.10\,m clearance, which was never used to train PHP. Tab.~\ref{tab:supp_php} lists every version we tested on it. The teacher learns to crouch: in its training environment, its mean error during the crouch is about 8\,mm in pelvis height and 5\,cm in body position. The students do not: none succeeded on the overhang. They fall or stop before or at
the slab. To find out why, we measured how often the student starts a crouch in its own training environment, i.e., drops its pelvis by more than 10\,cm within 1\,s of the reference onset. The first student does so in 8\% of the cases.
Its camera points 27$^{\circ}$ down with a 58.6$^{\circ}$ vertical field of view and sees almost nothing above eye height, so the slab appears only about 0.6\,m ahead. We then retrained it with the 82.3$^{\circ}$ field of view that
\model{} uses on the G1, which sees the slab from about 1.5\,m. On a revised training scene it starts a crouch in 33\% of the cases, against 2\% for the narrow camera on the same scene, but it still fails on the overhang. Adding PHP's off-path clutter, or training 5,000 more iterations without it also did not help.

\section{Why \model{} Crawls}
\label{sec:supp_conserv}
With SONIC, \model{} sometimes crawls where a higher posture might be enough, and it rarely stands up again. We look at
how much of this comes from the controller and how much from our model. At the end of this section we describe two
run-time fixes that reduce it in side-step scenes.
\vspace{-10pt}
\paragraph{Same overhang, different controllers.} We ran model~B, without the fixes below, with five controllers in 25
overhang scenes of the sweep, five at each clearance, with identical obstacles. The scenes are in the office, which is a
training environment, and all five controllers are in the training data. Tab.~\ref{tab:supp_ctrl_choice} shows the
results. URMA can only walk, and it stalls when the clearance is below its height (1.19\,m). Spot walks until the
overhang is close to its own height (0.98\,m), then crouches. SONIC crouches at 1.30 and 1.20\,m and crawls from
1.10\,m down. GR00T also goes lower, but its lowest posture is 1.03\,m, so it stalls at 1.00\,m. AMO uses its lowest
posture at every clearance.
\vspace{-10pt}
\paragraph{Why SONIC crawls.} SONIC is 1.06\,m tall in a crouch and 0.61\,m in a crawl, so at 1.10\,m the crouch leaves
only 4\,cm and the crawl 49\,cm. The training labels agree (Tab.~\ref{tab:supp_label_choice}): from an upright posture,
the crawl succeeds in 77\% of the branches and the crouch in 21\%. GR00T is the opposite, with 26\% for the lowest posture
and 40\% for the higher one, and it uses the higher one at 1.30 and 1.20\,m. AMO's higher bend succeeds in only 11\%,
which may explain why it always goes lowest. For SONIC, crawling at 1.10\,m and below is a reasonable choice.
\vspace{-10pt}
\paragraph{Where \model{} is too conservative.} We see three problems. \emph{(i) It does not stand up again.} In the 25
scenes, SONIC went low in 24 runs and never stood up. AMO stood up in 0 of 25 runs, GR00T in 4 of 25, and Spot in 0 of
12. In seven scenes of Table~1 that we ran with model~B, all 112 runs that went low stayed low. The time rule is a
likely cause. SONIC's crawl is fast, and standing up includes a 3\,s stop, so standing up is slower than crawling the
rest of the way. Standing up from a crawl succeeds in 75\% of the overhang branches, but only 1\% still count as a
success after the rule; on terrain it drops from 56\% to 5\%. It is not the only cause: model~A was trained without the
rule and also crawled through most of the scenes we inspected.

\begin{table}[H]
\centering
\caption{\textbf{What the training labels say} in overhang scenes: success (\%) of the branches. Top: chosen while
upright, with the backup label. Bottom: standing up from the lowest posture, before and after the time rule.}
\label{tab:supp_label_choice}
\small
\setlength{\tabcolsep}{4pt}
\begin{tabular}{@{}l ccc@{}}
\toprule
 & SONIC & AMO & GR00T \\
\midrule
Upright: walk             & 55 & 38 & 38 \\
Upright: higher low mode  & 21 & 11 & 40 \\
Upright: lowest mode      & 77 & 40 & 26 \\
\midrule
Low: stand up, before time rule & 75 & 59 & 62 \\
Low: stand up, after time rule  & 1  & 26 & 6 \\
\bottomrule
\end{tabular}
\end{table}

\emph{(ii) It crawls when no mode looks good.} If every mode has a low predicted success, Eq.~13 is decided by small
differences. When SONIC starts to crawl in the window scene, the median predicted success is 0.05 for crawling and 0.03
for walking. On wet mud it is 0.17 and 0.09.


\begin{table}[H]
\centering
\caption{\textbf{Same overhang scenes, different controllers.} Most used behavior mode, its share of the decision steps
(\%), and successful runs out of 5, at each clearance. All runs use the same model and the same 25 scenes; deep bend:
lowest pelvis and torso posture of the controller. Grey: no run succeeded. Scenes too dark for the robot's camera are
run at night with the head light, all others in daylight; at 1.30\,m this differs between controllers, below 1.30\,m
all runs are in daylight.}
\label{tab:supp_ctrl_choice}
\footnotesize
\setlength{\tabcolsep}{2.5pt}
\begin{tabular}{@{}l ccccc@{}}
\toprule
 & \multicolumn{5}{c}{Clearance under the overhang} \\
\cmidrule(l){2-6}
Controller & 1.30\,m & 1.20\,m & 1.10\,m & 1.00\,m & 0.90\,m \\
\midrule
G1, SONIC & crouch & crouch & crawl & crawl & crawl \\
 & 55\%, 5/5 & 89\%, 5/5 & 89\%, 5/5 & 89\%, 5/5 & 92\%, 5/5 \\
\midrule
G1, AMO & deep bend & deep bend & deep bend & deep bend & deep bend \\
 & 65\%, 5/5 & 74\%, 5/5 & 84\%, 5/5 & 86\%, 5/5 & 89\%, 5/5 \\
\midrule
G1, GR00T & bend & bend & deep bend & \textcolor{black!50}{deep bend} & \textcolor{black!50}{deep bend} \\
 & 59\%, 5/5 & 61\%, 5/5 & 72\%, 5/5 & \textcolor{black!50}{79\%, 0/5} & \textcolor{black!50}{57\%, 0/5} \\
\midrule
G1, URMA & walk & walk & \textcolor{black!50}{walk} & \textcolor{black!50}{walk} & \textcolor{black!50}{walk} \\
 & 100\%, 5/5 & 100\%, 5/5 & \textcolor{black!50}{100\%, 0/5} & \textcolor{black!50}{100\%, 0/5} & \textcolor{black!50}{100\%, 0/5} \\
\midrule
Spot, RELIC & walk & walk & walk & crouch & crouch \\
 & 100\%, 5/5 & 100\%, 5/5 & 71\%, 5/5 & 93\%, 5/5 & 95\%, 5/5 \\
\bottomrule
\end{tabular}
\end{table}
\begin{figure*}[p]
\centering
\includegraphics[width=0.9\linewidth]{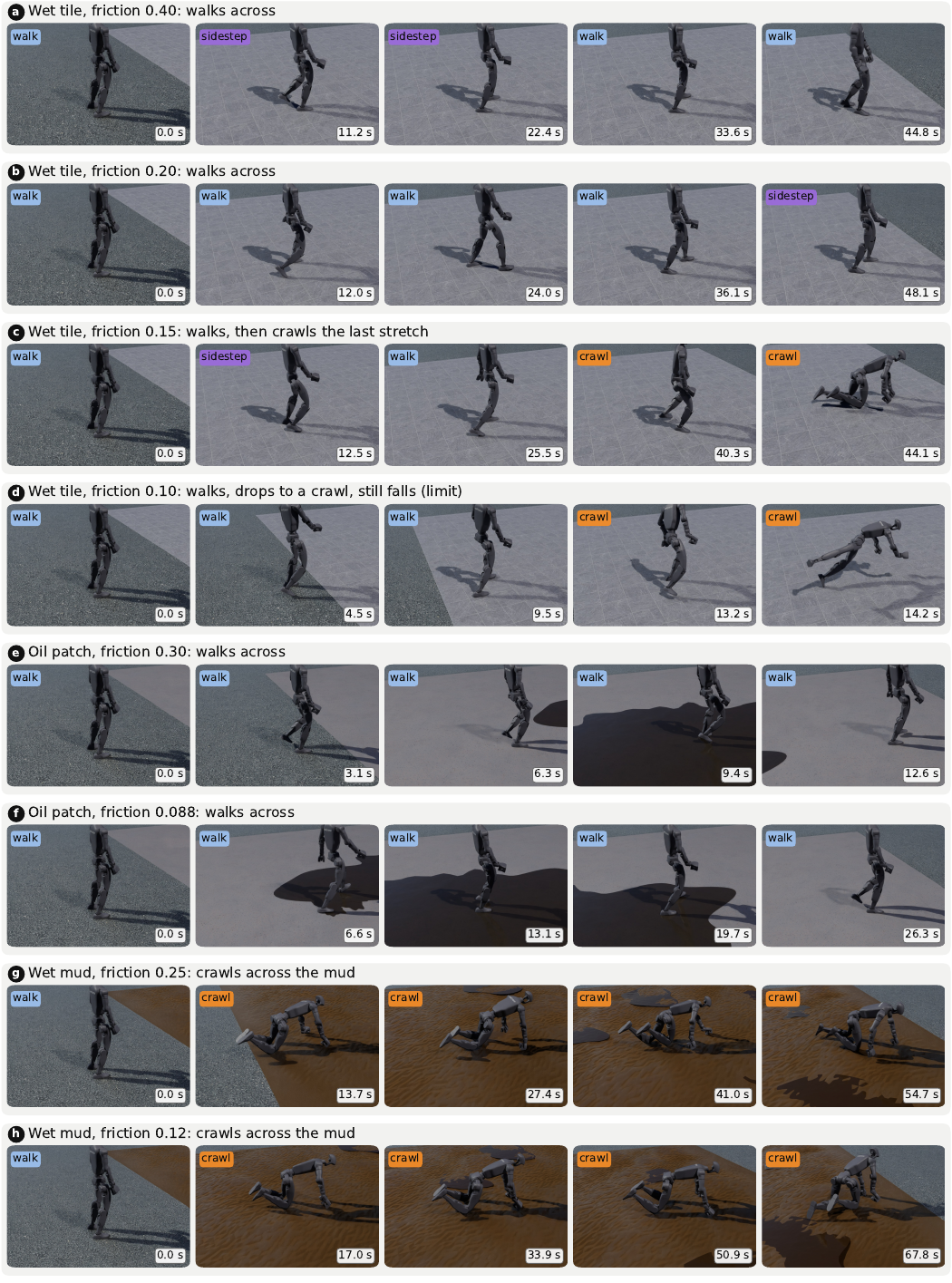}
\caption{\textbf{Slippery-surface sweep, one run per level} (G1, SONIC, \model{}). Each row shows five frames of one run
with the time and the behavior mode that \model{} selected (chip). Row (d) is a failure at the hardest wet-tile level:
\model{} drops to a crawl, but the robot still falls.success rates are in
Tab.~\ref{tab:supp_sweep20}.}
\label{fig:supp_film_fric}
\end{figure*}

\begin{figure*}[p]
\centering
\includegraphics[width=0.9\linewidth]{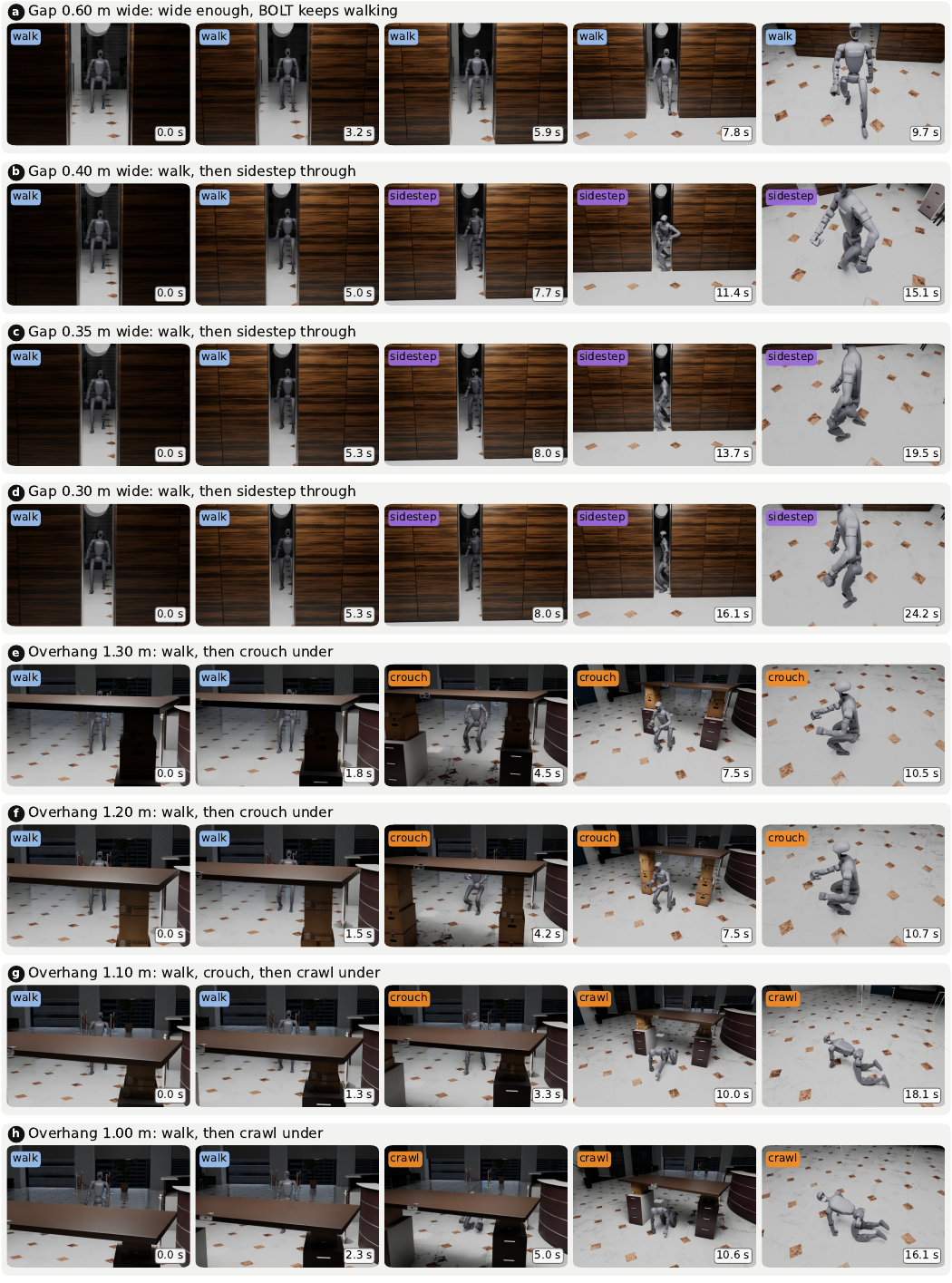}
\caption{\textbf{Gap and overhang sweep, one run per level} (G1, SONIC, \model{}). (a--d) Gap width from 0.60 to 0.30\,m:
\model{} walks through the wide gap and sidesteps through the narrow ones. (e--h) Clearance from 1.30 to 1.00\,m: it
crouches under the higher overhangs and crawls under the lower ones. All runs shown are successful; success rates are in
Tab.~\ref{tab:supp_sweep20}.}
\label{fig:supp_film_geom}
\end{figure*}

\end{document}